\documentclass[letterpaper]{article} 
\usepackage[preprint]{aaai2027}  
\usepackage[hyphens]{url}  
\usepackage{graphicx} 
\usepackage{natbib}  
\usepackage{caption} 
\usepackage{booktabs}
\usepackage{array}
\usepackage{xcolor}
\usepackage{amsmath}
\usepackage{amssymb}
\usepackage{tikz}
\usetikzlibrary{arrows.meta,positioning}
\newcommand{\rev}[1]{#1}
\newcommand{\amn}[1]{#1}

\title{One Objective Is Not Enough: Benchmarking Complementary\\Learning Objectives for Robust World Models}
\author{
    Shubh Garg\textsuperscript{\rm 1},
    Divyansh Pandey\textsuperscript{\rm 2},
    Kapil Wanaskar\textsuperscript{\rm 3},
    Aman Chadha\textsuperscript{\rm 4}\thanks{Work done outside role at Google.},\\
    Vinija Jain\textsuperscript{\rm 4}\footnotemark[1],
    Gaytri Jena\textsuperscript{\rm 5},
    Amit Sheth\textsuperscript{\rm 1}
}
\affiliations{
    \textsuperscript{\rm 1}IAIRO, India \quad
    \textsuperscript{\rm 2}Independent Researcher \quad
    \textsuperscript{\rm 3}Canva, USA\\
    \textsuperscript{\rm 4}Google, USA \quad
    \textsuperscript{\rm 5}University of California, Berkeley, USA
}

\begin{document}
\maketitle

\begin{abstract}
We introduce a diagnostic benchmark and controlled multi-objective training framework to characterize the role of complementary learning objectives in nuisance-robust world models. First, diagnostic evaluation reveals systematic confounding: a large pretrained video world model (V-JEPA~2) ranks lighting changes above moved objects after camera rotation (AUC 0.40), while seven prediction-based objectives trained with one architecture reach at most 0.55 AUC on revisits. Second, \amn{an identifiability proposition with explicit rank and nuisance-coverage assumptions, tested by a pre-registered simulation sweep,} explains why prediction loss alone does not guarantee separation of world change from nuisance, while paired supervision can separate covered nuisance directions. Third, our benchmark comprises six test sets (9,311 pairs), spanning held-out simulated houses, real rescans and kitchens, with trivial and supervised reference scores and pre-registered decision rules. Fourth, \emph{interaction contrast} introduces a second objective, needing no manual change annotations, through equal-weight scalarization, improving revisit AUC from 0.54 to 0.77 and raising discrimination under darkness to an AUC point estimate of 0.54 (0.06 to 0.28 for prediction-based baselines). Relative to DINOv3, the normal-light difference is not statistically significant. Objective-component ablations and multidimensional evaluations characterize the sources of robustness gains and the remaining performance trade-offs.
\end{abstract}

\section{Introduction}

Robust world models must satisfy complementary learning requirements: predicting future observations, retaining sensitivity to physical changes and suppressing nuisance-induced appearance variation. Predictive world models learn latent futures through prediction objectives~\citep{lecun2022path,assran2025vjepa2,zhou2024dinowm}, while violation-of-expectation evaluations interpret prediction surprise as evidence of physical understanding~\citep{garrido2025intuitive}. However, an externally moved object and changes in lighting, exposure or dust can both contribute to prediction error. This creates an objective-design question: can predictive learning alone support reliable change discrimination, or does robustness require complementary supervision?

\begin{figure}[!t]
\centering
\includegraphics[width=0.50\columnwidth]{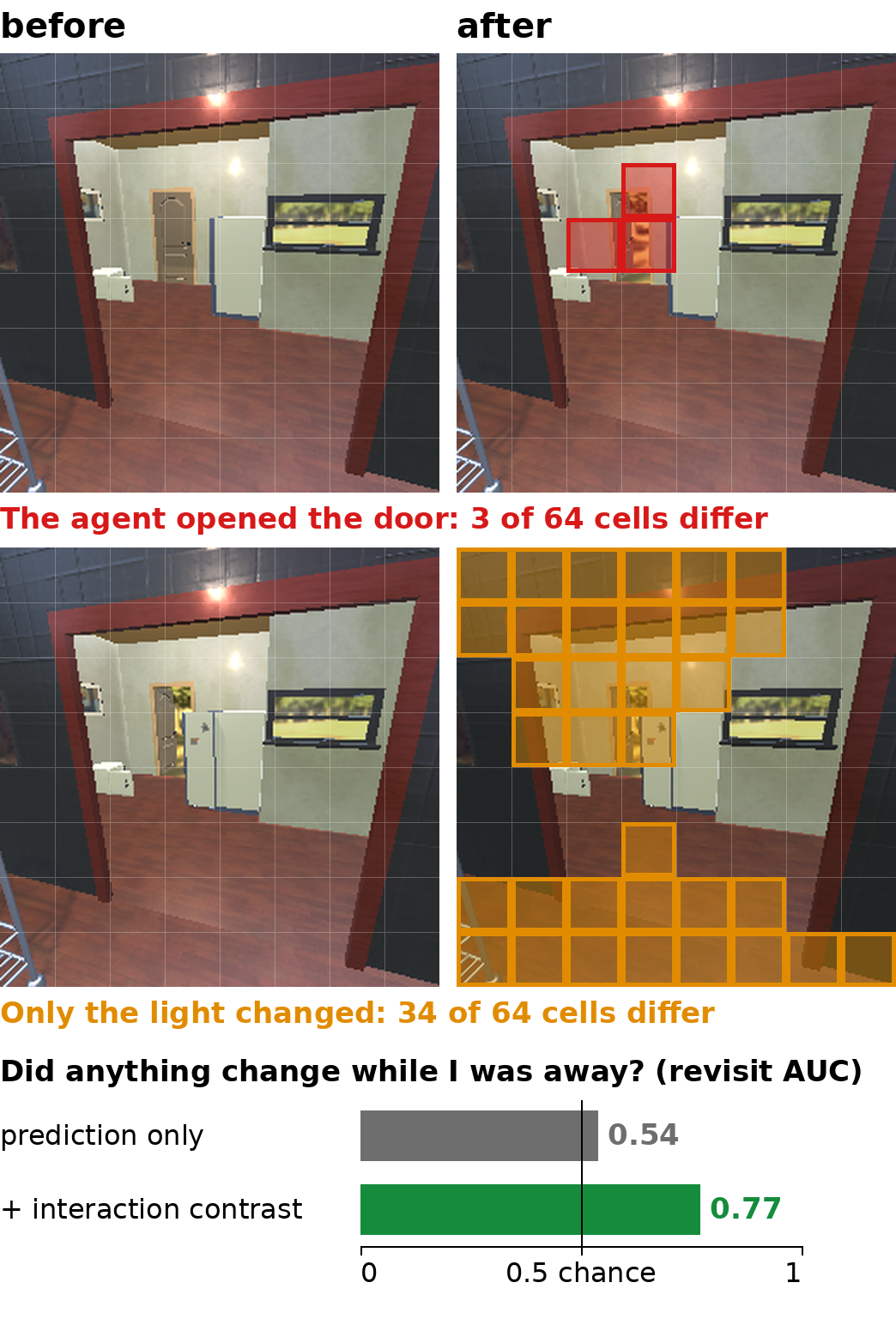}
\caption{\textbf{Why one objective is not enough.} Real frames from simulated houses; boxes mark cells whose pixels differ (the training rule). A prediction-only world model is surprised by both rows. Bars: revisit AUC in 100 held-out houses (2,001 pairs, three seeds) without and with interaction contrast.}
\label{fig:hook}
\end{figure}

Figure~\ref{fig:hook} shows the failure on real frames. We treat prediction and interaction contrast as one two-objective problem and study a single fixed scalarization, not the Pareto-optimal trade-offs that multi-objective treatments of multi-task learning seek~\citep{sener2018mtl}.

\paragraph{Contributions.}
(i) A diagnostic evaluation across a large video world model and seven prediction-based objectives; (ii) a mathematical characterization of when paired supervision separates covered nuisance directions; (iii) a validated benchmark of six test sets (9,311 pairs); (iv) controlled objective comparisons of interaction contrast, its components and provenance.

\section{Diagnostic Evaluation: Does Surprise Mean Change?}

\textbf{Change attribution under viewpoint variation.} We distinguish environmental change from appearance variation between observations $A$ and $B$ separated by agent movement: someone may have moved an object, the appearance (lighting, exposure, dust) may have changed, or both. A world model with encoder $E$ and action-conditioned predictor $P$ scores each patch $c$ by its residual $r_c = 1-\cos\big(P(E(A),a)_c,\,E(B)_c\big)$ and the pair by $\max_c r_c$.

\textbf{A pretrained video world model.} Frozen V-JEPA~2 (ViT-L)~\citep{assran2025vjepa2}, read with its own surprise, ranks real changes above lighting changes without camera motion (AUC 0.78 in held-out houses, 0.66 in unseen rooms) but reverses this ordering after a $30^\circ$ turn (0.40 and 0.39). As a two-frame diagnostic, this characterizes a failure mode rather than standard video benchmark performance.

\textbf{Seven objectives, one architecture.} The revisit limitation persists across objectives: every prediction-based model, including two re-implemented action-aware objectives, reaches at most 0.55 AUC in held-out houses under a shared encoder, predictor, data and 12k-step schedule (Table~\ref{tab:main}, upper block).

\textbf{Nuisance, change rate and viewpoint.} The darkness comparison reveals nuisance-dominated residuals: in unseen ChangeSim warehouses~\citep{park2021changesim}, prediction-only models rank darkened unchanged cells above real changes under normal light (AUC 0.06 to 0.28). Prediction-only discrimination is sensitive to external-change prevalence: increasing the share of training steps with an external change from 0\% to 50\% lowers same-pose AUC from 0.856 to 0.755 ($-0.101^*$). Viewpoint alignment matters: without it, revisit AUC in unseen rooms is 0.48 to 0.58 across models, and walkthrough-based adaptation reaches at most 0.52.

\begin{table}[t]
\centering\small
\caption{Held-out ProcTHOR houses (100 houses; 1,647 same-pose and 2,001 revisit pairs), AUC (three seeds). Same pose: real change vs.\ lighting. Revisit: change vs.\ no change after a $30^\circ$ turn and a 0.25\,m step. Upper block: IC and prediction-based comparison models (DWM and MotionJEPA re-implemented); lower block: IC component ablations. Bold: best per column.}
\label{tab:main}
\begin{tabular}{@{}lcc@{}}
\toprule
Model & same pose $\uparrow$ & revisit $\uparrow$ \\
\midrule
\textbf{Prediction + IC (ours)} & \textbf{0.956} & \textbf{0.769} \\
\midrule
prediction + augmentation invariance & 0.850 & 0.544 \\
prediction, frozen \mbox{DINOv3} & 0.807 & 0.498 \\
prediction + world-action labels & 0.801 & 0.542 \\
prediction, with actions & 0.800 & 0.537 \\
prediction, no actions & 0.489 & 0.417 \\
DWM~\citep{dwm2026} & 0.780 & 0.541 \\
MotionJEPA~\citep{karmann2026motionjepa} & 0.660 & 0.435 \\
\midrule
\quad no jitter term & 0.953 & 0.752 \\
\quad push only (no pull) & 0.944 & 0.644 \\
\quad consecutive frames as pairs & 0.873 & 0.584 \\
\quad no push term & 0.562 & 0.473 \\
\quad random cells pushed & 0.558 & 0.411 \\
\bottomrule
\end{tabular}
\end{table}

\section{Mathematical Characterization}

\amn{Let observations be $x = M_w w + M_n n + \varepsilon$ with world state $w\in\mathbb{R}^k$, nuisance $n\in\mathbb{R}^m$ and $[M_w\;M_n]$ of full column rank. Both factors change between views independently of the agent's action. The agent's own interactions move a subspace $R$ of world directions ($\dim R=r$), and nuisance pairs re-draw a subspace $C$ of nuisance directions ($\dim C=c$). Interaction contrast pulls nuisance-pair codes together and keeps self-caused pairs at least a margin $\gamma$ apart per unit of change.}

\amn{\textbf{Proposition.} (a) If a world and a nuisance coordinate have the same statistics, including their response to actions, swapping them leaves the distribution of transitions $(x_t,a_t,x_{t+1})$ unchanged, so any score learned from transitions alone has AUC at most $1/2$ under one of the two labellings. (b) Every linear encoder $F$ satisfying both contrast terms has $FM_nv=0$ for $v\in C$ and $\|FM_wu\|\ge\gamma\|u\|$ for $u\in R$; if $r=k$ and $c=m$, the code discards $n$ and is injective in $w$. (c) Off coverage, nothing is guaranteed: some such encoders respond to an uncovered nuisance direction more than to any bounded world change. Part (b) applies the paired-view result of \citet{vonkugelgen2021content} to the residual; without such structure, disentanglement is not identifiable~\citep{locatello2019challenging}. In these terms, augmentation invariance supplies only coverage $c$; the push term supplies the rank $r$.}

\amn{\textbf{Sweeping rank and coverage.} The proposition is falsifiable in simulation. We varied $r$ and $c$ from 0 to 4 (four world and four nuisance directions, five seeds each), with predictions and a threshold $\tau=0.90$ hashed before the 25 runs. Prediction-only training gives AUC 0.50 with or without actions. With interaction contrast, AUC rises with coverage at every rank, from 0.51--0.70 at $c{=}0$ to 0.95--0.97 at $c{=}4$. Covered nuisance is separated from pushed world change in all 16 cells with $r,c\ge1$ (0.964--0.979), while uncovered nuisance stays confounded (0.52--0.71). Coverage, not the number of world directions moved, decides where interaction contrast succeeds (Appendix Table~\ref{tab:sweep}).}

\section{A Validated Benchmark}

Our diagnostic benchmark separates world change from appearance variation across viewpoints and domains through six test sets, all evaluated without target-domain training (Table~\ref{tab:bench}; 3RScan informed the learning rate shared by all trained models): held-out ProcTHOR houses for same-pose and revisit pairs, unseen iTHOR rooms (RoomR)~\citep{weihs2021rearrangement}, unseen ChangeSim warehouses under darkness and dust, real indoor rescans (3RScan), and real videos where people moved objects (SceneDiff, from HD-EPIC).

\begin{table}[t]
\centering\footnotesize\setlength{\tabcolsep}{3pt}
\caption{The benchmark: six test sets, 9,311 pairs (count per row), scored for raw \mbox{DINOv3}, the action-conditioned prediction model (base) and interaction contrast (IC). Same pose: real change vs.\ lighting. Revisit: change vs.\ no change after the agent moves; RoomR and 3RScan rows use a 3D warp and a backbone learning rate $\times0.1$ for every trained model, with IC trained on two simulators. ChangeSim: changed cells in normal light vs.\ unchanged cells in darkness. SceneDiff: cell AUC. Bold: best per row.}
\label{tab:bench}
\begin{tabular}{@{}lccc@{}}
\toprule
Test set (pairs) & \mbox{DINOv3} $\uparrow$ & base $\uparrow$ & IC $\uparrow$ \\
\midrule
THOR same pose (1,647) & 0.897 & 0.800 & \textbf{0.956} \\
THOR revisit (2,001) & 0.524 & 0.537 & \textbf{0.769} \\
RoomR revisit, unseen (2,367) & 0.616 & 0.600 & \textbf{0.673} \\
3RScan revisit, real (1,384) & 0.764 & 0.753 & \textbf{0.773} \\
ChangeSim, darkness (1,662) & 0.257 & 0.237 & \textbf{0.539} \\
SceneDiff kitchens, real (100) & 0.553 & 0.537 & \textbf{0.728} \\
SceneDiff varied, real (150) & \textbf{0.701} & 0.632 & 0.661 \\
\bottomrule
\end{tabular}
\end{table}

\textbf{Benchmark validity and task difficulty.} Reference scores distinguish same-pose from revisit difficulty: on same-pose pairs, maximum-minus-median distance on raw \mbox{DINOv3} patches reaches 0.927 and the released supervised detector CYWS-3D~\citep{sachdeva2023cyws3d} reaches 0.944; on revisits, trivial pixel and feature scores reach at most 0.57. The real-data scores and decision rules for SceneDiff~\citep{scenediff} and DROID~\citep{khazatsky2024droid} were pre-registered before those data were downloaded. Intervals are 95\% bootstraps over houses, sequences or pairs, with three seeds averaged inside each resample; $^*$ marks intervals that exclude zero, n.s.\ = not significant, and numbers are AUC (0.5 = chance, 1 = perfect) or AUC differences. Pair lists and scoring code will be released at camera-ready.

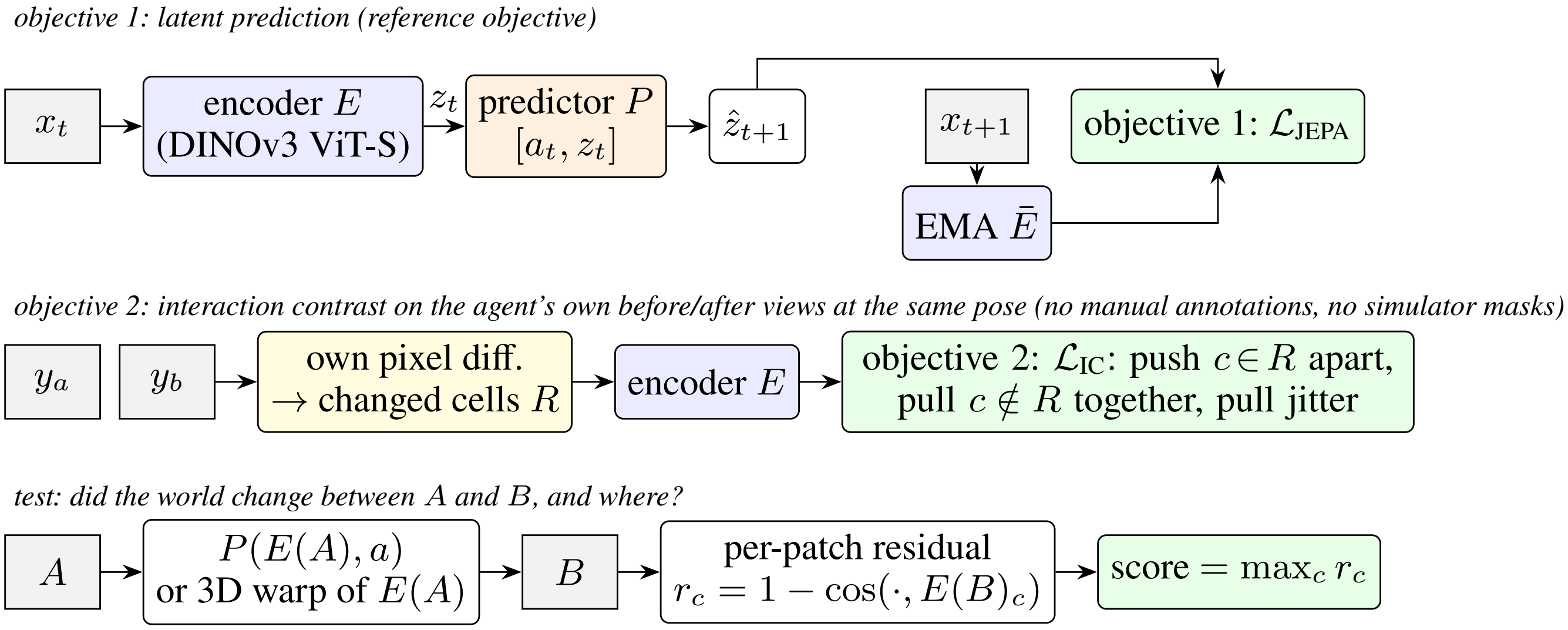
\begin{figure*}[t]
\centering
\resizebox{\textwidth}{!}{%
\begin{tikzpicture}[
  font=\footnotesize, >=Stealth,
  box/.style={draw, rounded corners=2pt, minimum height=0.62cm, align=center, inner sep=3pt},
  enc/.style={box, fill=blue!8},
  pred/.style={box, fill=orange!12},
  loss/.style={box, fill=green!10},
  img/.style={draw, minimum width=0.8cm, minimum height=0.62cm, fill=gray!10}]
\node[img] (xt) at (0,0) {$x_t$};
\node[enc, right=0.35cm of xt] (e1) {encoder $E$\\(\mbox{DINOv3} ViT-S)};
\node[pred, right=0.35cm of e1] (p) {predictor $P$\\$[a_t, z_t]$};
\node[box, right=0.35cm of p] (zh) {$\hat z_{t+1}$};
\node[img, right=1.0cm of zh] (xt1) {$x_{t+1}$};
\node[enc, below=0.18cm of xt1] (ema) {EMA $\bar E$};
\node[loss, right=0.35cm of xt1] (lj) {objective 1: $\mathcal{L}_{\text{JEPA}}$};
\draw[->] (xt) -- (e1); \draw[->] (e1) -- node[above]{$z_t$} (p); \draw[->] (p) -- (zh);
\draw[->] (zh.north) -- ++(0,0.25) -| (lj.north); \draw[->] (xt1) -- (ema); \draw[->] (ema.east) -| (lj.south);
\node[anchor=west, font=\scriptsize\itshape] at (-0.45,0.9) {objective 1: latent prediction (reference objective)};
\node[img] (ya) at (0,-2.15) {$y_a$};
\node[img, right=0.15cm of ya] (yb) {$y_b$};
\node[box, right=0.35cm of yb, fill=yellow!15] (mask) {own pixel diff.\\$\to$ changed cells $R$};
\node[enc, right=0.35cm of mask] (e2) {encoder $E$};
\node[loss, right=0.35cm of e2, text width=4.6cm] (lic) {objective 2: $\mathcal{L}_{\text{IC}}$: push $c\!\in\!R$ apart,\\ pull $c\!\notin\!R$ together, pull jitter};
\draw[->] (yb) -- (mask); \draw[->] (mask) -- (e2); \draw[->] (e2) -- (lic);
\node[anchor=west, font=\scriptsize\itshape] at (-0.45,-1.53) {objective 2: interaction contrast on the agent's own before/after views at the same pose (no manual annotations, no simulator masks)};
\node[img] (A) at (0,-3.75) {$A$};
\node[box, right=0.35cm of A] (pa) {$P(E(A), a)$\\or 3D warp of $E(A)$};
\node[img, right=0.35cm of pa] (B) {$B$};
\node[box, right=0.35cm of B] (r) {per-patch residual\\$r_c = 1-\cos(\cdot,E(B)_c)$};
\node[loss, right=0.35cm of r] (s) {score $=\max_c r_c$};
\draw[->] (A) -- (pa); \draw[->] (pa) -- (B); \draw[->] (B) -- (r); \draw[->] (r) -- (s);
\node[anchor=west, font=\scriptsize\itshape] at (-0.45,-3.13) {test: did the world change between $A$ and $B$, and where?};
\end{tikzpicture}}
\caption{\textbf{A two-objective world model.} Objective 1 (top): the predictive reference objective of every world-model comparison. Objective 2 (middle): interaction contrast on the agent's own before/after views, with changed cells from its own pixel difference. Test (bottom): the change score is the largest per-patch residual between the predicted (or 3D-warped) and observed view.}
\label{fig:method}
\end{figure*}

\section{Controlled Training Interventions}

\textbf{Controlled architectural comparison.} World-model variants share \mbox{DINOv3} \mbox{ViT-S/16}~\citep{simeoni2025dinov3} (last two blocks trainable except in the frozen-encoder baseline), an $8{\times}8$ token grid from a token head, and a four-layer predictor (action-conditioned except for the action-free comparator) with EMA-encoder targets (latent prediction loss plus a variance term). Interaction contrast introduces one term without manual change annotations that grounds learning in the agent's recorded same-pose observations $y_a,y_b$ before and after it opens, toggles, moves or removes an object; a cell counts as changed when more than 3\% of its pixels differ by more than $20/255$. With $d_c = 1-\cos(E(y_a)_c, E(y_b)_c)$, changed cells $R$, unchanged cells $U$ and a photometric jitter $\tilde y_a$:\predisplaypenalty=0
\begin{align*}
\mathcal{L}_{\text{IC}} ={}& \tfrac{1}{|R|}\textstyle\sum_{c\in R}\max(0,\,0.5-d_c) + \tfrac{1}{|U|}\textstyle\sum_{c\in U} d_c\\
&+ \tfrac{1}{64}\textstyle\sum_c \big(1-\cos(E(y_a)_c, E(\tilde y_a)_c)\big),
\end{align*}
and the two objectives define $\min_\theta\big(\mathcal{L}_{\text{JEPA}},\mathcal{L}_{\text{IC}}\big)$, combined by fixed-weight linear scalarization, $\mathcal{L}=\mathcal{L}_{\text{JEPA}}+\lambda\mathcal{L}_{\text{IC}}$ with $\lambda=1$ (Figure~\ref{fig:method}). \rev{Other weights give similar detection ($\lambda=0.3$, 1, 3: revisit 0.784, 0.769, 0.752), but prediction error on unchanged revisits rises from 0.031 without IC to 0.068--0.076, a cost in prediction accuracy.} To isolate objective effects, the controlled THOR-only variants share exploration data from 300 ProcTHOR houses~\citep{deitke2022procthor} in AI2-THOR~\citep{kolve2017ai2thor}.

\textbf{Localized evidence improves the residual's discrimination of environmental change.} Interaction contrast (IC) reaches 0.769 on revisits against 0.537 for the base model ($+0.232$~[0.179, 0.281]$^*$, Table~\ref{tab:main}). Adding world-action labels instead yields a $+0.001$ same-pose difference, so the gain comes from localized evidence, not action-level supervision. Without change labels, IC differs from CYWS-3D on the same-pose test by $+0.013$~[$-0.007$, 0.033] (n.s.); CYWS-3D localizes better (0.98).

\textbf{Beyond contrastive learning and augmentation invariance.} Instance-level contrastive learning contrasts whole images against other images~\citep{chen2020simclr}, and augmentation invariance pulls together views that differ by designer-chosen transformations~\citep{vonkugelgen2021content}; both specify only what the code should ignore. IC compares the patches of one scene before and after the agent's own action: the action decides which patches are pushed apart, and the unchanged patches of the same pair are pulled together. Prediction with augmentation invariance reaches 0.544 on revisits against 0.769 (Table~\ref{tab:main}), and IC's own photometric jitter contributes $+0.004$ same pose (n.s.) and $+0.017^*$ revisit, whereas the push term contributes $+0.394$~[0.360, 0.427]$^*$ and $+0.296$~[0.254, 0.340]$^*$. Location carries the signal: a size-matched random-cell substitution falls below the base model ($-0.241^*$ same pose), and consecutive-frame pairing trails IC on revisits by $0.185$~[0.134, 0.235]$^*$. Unchanged-cell attraction supports revisit discrimination (push only: 0.644), and prediction adds to the encoder (0.735 to 0.770, $+0.035$~[0.008, 0.065]$^*$; 0.04 to 0.09 for baseline models).

\textbf{Provenance.} A pre-registered interaction-provenance comparison tests whether the agent must know which pairs it caused: in simulation, an active learner that knows it did not cause lighting changes leads a passive learner that labels every pair by pixel difference by $+0.263$~[0.230, 0.295]$^*$ same pose, and one that normalises brightness first by $+0.140$~[0.117, 0.164]$^*$. On 3,753 real robot episodes (DROID), IC trained on the robot's own pairs improves on \mbox{DINOv3} by $+0.089$~[0.057, 0.121]$^*$ on SceneDiff; with exposure changes of 1 to 8\% between DROID frames, pixel-difference labels do as well (active minus passive $-0.009$~[$-0.015$, $-0.001$]).

\textbf{Change rate, nuisance and hyperparameters.} IC stays stable as the external-change rate grows (0.928, 0.956, 0.957 same pose at 10, 30, 50\%) and leads the base model on revisits by $+0.21$ to $+0.23^*$ at every level. In darkness it raises discrimination to 0.539 (Table~\ref{tab:bench}), leading \mbox{DINOv3} by $+0.282$~[0.235, 0.339]$^*$ (dust: $+0.193$~[0.118, 0.256]$^*$); without the push term, AUC is 0.292. With the margin and thresholds fixed in advance, a sensitivity analysis yields same-pose AUCs of 0.928 to 0.964. Per condition (Table~\ref{tab:cs}), IC leads \mbox{DINOv3} in darkness ($+0.073^*$) and dust ($+0.057^*$), with a non-significant normal-light difference ($-0.019$~[$-0.045$, 0.012]); PyBullet-only training transfers to THOR (0.876 vs.\ 0.650 for the base model; Table~\ref{tab:xsim}).

\begin{table}[t]
\centering\footnotesize\setlength{\tabcolsep}{2.1pt}
\caption{ChangeSim warehouses (unseen simulator, 1,662 pairs), cell AUC. Left: changed cells under normal light vs.\ unchanged cells under darkness or dust (below 0.5: nuisance ranked above real change). Right: both classes under the same condition. Bold: best per column.}
\label{tab:cs}
\begin{tabular}{@{}lcc@{\hspace{0.5em}}ccc@{}}
\toprule
& \multicolumn{2}{c}{change vs.} & \multicolumn{3}{c}{within condition} \\
Model & dark $\uparrow$ & dust $\uparrow$ & normal $\uparrow$ & dark $\uparrow$ & dust $\uparrow$ \\
\midrule
\mbox{DINOv3} (raw) & 0.257 & 0.417 & \textbf{0.705} & 0.577 & 0.616 \\
prediction, with actions & 0.237 & 0.369 & 0.639 & 0.549 & 0.552 \\
prediction, no actions & 0.060 & 0.180 & 0.604 & 0.533 & 0.532 \\
+ augmentation invariance & 0.278 & 0.410 & 0.647 & 0.578 & 0.578 \\
+ IC without push & 0.292 & 0.290 & 0.502 & 0.463 & 0.469 \\
\textbf{+ IC (ours)} & \textbf{0.539} & \textbf{0.610} & 0.687 & \textbf{0.650} & \textbf{0.673} \\
\bottomrule
\end{tabular}
\end{table}

\begin{table}[t]
\centering\footnotesize\setlength{\tabcolsep}{3.5pt}
\caption{Training domains vs.\ test domains, same-pose AUC (three seeds; 2,303 PyBullet, 1,647 THOR and 1,567 RoomR pairs; \mbox{DINOv3}: no training). \rev{Both two-simulator rows use the same training data.} Bold: best per column.}
\label{tab:xsim}
\begin{tabular}{@{}lccc@{}}
\toprule
Model (training data) & PyBullet $\uparrow$ & THOR $\uparrow$ & RoomR $\uparrow$ \\
\midrule
\mbox{DINOv3} (none) & 0.560 & 0.897 & 0.944 \\
prediction only (THOR) & 0.629 & 0.800 & 0.860 \\
pred.\ + IC (THOR) & 0.546 & 0.956 & 0.934 \\
prediction only (PyBullet) & 0.108 & 0.650 & 0.718 \\
pred.\ + IC (PyBullet) & 0.841 & 0.876 & 0.948 \\
\rev{prediction only (both)} & \rev{0.122} & \rev{0.716} & \rev{0.772} \\
pred.\ + IC (both) & \textbf{0.860} & \textbf{0.970} & \textbf{0.970} \\
\bottomrule
\end{tabular}
\end{table}

\textbf{Coverage and geometry.} Training-domain coverage influences cross-simulator transfer: under THOR-only training, IC reaches 0.546 on PyBullet tabletops~\citep{coumans2016pybullet} against 0.629 for the base model, while the two-simulator IC configuration has the highest same-pose scores on all three simulators (Table~\ref{tab:xsim}); PyBullet revisits show a remaining performance trade-off (0.593 against 0.613, $-0.02^*$). \rev{A prediction-only model trained on the same two-simulator data stays far below (0.122, 0.716 and 0.772; THOR revisits 0.525 against 0.753), so the gain comes from the second objective, not from the extra data.} A training-free 3D warp with metric depth~\citep{yang2024dav2}, applied identically to every model, improves revisit discrimination: IC leads equally treated models on unseen rooms ($+0.072^*$) and real 3RScan rescans~\citep{wald2019rio} ($+0.021^*$); against \mbox{DINOv3} on the rescans the difference is $+0.009$~[$-0.005$, \amn{0.022}], not significant. A pre-registered split by exposure shift gives $-0.016$ (n.s.).

\textbf{Real kitchens.} Scored zero-shot on kitchen videos where people moved objects (SceneDiff, \citealp{scenediff}, from HD-EPIC, \citealp{perrett2025hdepic}), IC improves on \mbox{DINOv3} by $+0.174$~[0.134, 0.216]$^*$ cell AUC. Pre-registered robustness checks support the within-kitchen improvement, including after excluding hand and arm cells; the improvement is not established for varied scenes (\amn{Appendix} Table~\ref{tab:kitchen}). RC-3D identifies a further generalization limitation: IC scores below \mbox{DINOv3} ($-0.05^*$) on this real test set released with CYWS-3D. \amn{Split by home, IC wins in all three kitchens (home bootstrap [0.134, 0.196]$^*$). On the varied scenes, with participant and device per video from the dataset authors, IC trails \mbox{DINOv3} by $-0.040$ with participants as homes ([$-0.082$, $-0.011$]$^*$, IC ahead for 1 of 6); no common device differs significantly, and the gap concentrates on the rarest devices ($-0.150^*$, 25 pairs; Appendix Table~\ref{tab:homes}). All real-data scores use the datasets' object-level masks.}

\section{Discussion}

Fixed-weight scalarization yields higher point-estimate AUC than the action-conditioned prediction baseline on all five ChangeSim dimensions (Table~\ref{tab:cs}); relative to \mbox{DINOv3} it improves four, with a non-significant normal-light difference, and cross-domain results show remaining transfer trade-offs (Table~\ref{tab:xsim}). They motivate two hypotheses for objective design in other multi-objective robustness settings: robustness depends on the nuisance variation the training pairs cover, and gains should be attributed to individual objective components, since misplaced evidence reduces AUC.

\textbf{Scope.} \amn{IC's gains hold at ViT-B and ViT-L (THOR revisit 0.823 and 0.833), and the varied-scene gap to \mbox{DINOv3} persists at every size (Appendix Table~\ref{tab:size}). Findings use} $8{\times}8$ grids; revisits in unseen places depend on depth and pose.

\textbf{Use of AI tools.} Claude (Anthropic) assisted with code and editing; ChatGPT (OpenAI) and Claude reviewed drafts; the authors verified all numbers.

\bibliography{refs}

\clearpage
\appendix
\amn{\section{Appendix: identifiability sweep, real-data splits and encoder sizes}}

\begin{table}[h]
\centering\footnotesize\setlength{\tabcolsep}{3pt}
\caption{\amn{\textbf{Identifiability sweep} (linear-Gaussian simulation), world-vs-nuisance AUC of the residual norm for IC, mean of five seeds. Rows: world directions moved by the agent's own changes ($r$ of 4); columns: nuisance directions covered by nuisance pairs ($c$ of 4). Prediction-only training: 0.495 (action-free), 0.505 (action-conditioned). The proposition guarantees full separation only at $r{=}c{=}4$. Bold: best per row.}}
\label{tab:sweep}
\begin{tabular}{@{}lccccc@{}}
\toprule
$r$ & $c{=}0$ $\uparrow$ & $c{=}1$ $\uparrow$ & $c{=}2$ $\uparrow$ & $c{=}3$ $\uparrow$ & $c{=}4$ $\uparrow$ \\
\midrule
4 & 0.703 & 0.773 & 0.828 & 0.901 & \textbf{0.966} \\
3 & 0.668 & 0.746 & 0.808 & 0.886 & \textbf{0.960} \\
2 & 0.627 & 0.717 & 0.787 & 0.878 & \textbf{0.955} \\
1 & 0.570 & 0.673 & 0.763 & 0.852 & \textbf{0.945} \\
0 & 0.505 & 0.632 & 0.740 & 0.846 & \textbf{0.959} \\
\bottomrule
\end{tabular}
\end{table}

\begin{table}[h]
\centering\footnotesize\setlength{\tabcolsep}{3pt}
\caption{Pre-registered robustness and generalization checks for the real-kitchen result, each a yes/no question, its answer and the evidence: IC minus \mbox{DINOv3} cell AUC, pair bootstrap, 100 kitchen pairs unless a count is given. Bold: a Yes.}
\label{tab:kitchen}
\begin{tabular}{@{}>{\raggedright\arraybackslash}p{1.47in}c>{\raggedright\arraybackslash}p{1.28in}@{}}
\toprule
Check & Answer & Evidence \\
\midrule
Does IC beat \mbox{DINOv3} in kitchens? & \textbf{Yes} & $+0.174$ [0.134, 0.216]$^*$ \\
Does it hold with per-pair AUC? & \textbf{Yes} & $+0.181$ [0.148, 0.213]$^*$ \\
Does it hold without hand cells? & \textbf{Yes} & $+0.176$ [0.134, 0.219]$^*$ \\
Does it hold for small and large objects? & \textbf{Yes} & $+0.206^*$ (52) / $+0.158^*$ (48) \\
Does it hold on sharp and blurry frames? & \textbf{Yes} & $+0.216^*$ (50) / $+0.134^*$ (50) \\
Does the base model gain too? & No & $-0.016$ [$-0.045$, 0.014] \\
Does IC beat \mbox{DINOv3} on 150 varied pairs? & No & $-0.040$ [\amn{$-0.082$}, \amn{0.005}] \\
\bottomrule
\end{tabular}
\end{table}

\begin{table*}[h]
\centering\footnotesize\setlength{\tabcolsep}{4pt}
\caption{\amn{\textbf{Real-world result split by home and camera}: IC $-$ \mbox{DINOv3} cell AUC with 95\% bootstrap interval over homes (device rows: over pairs, since locations were not recorded); ``IC wins'': homes or pairs where IC is ahead; ``leave-one-out'': range of the pooled difference when one home or pair is left out. Participant and device per varied video come from the SceneDiff authors; for 11 of the 150 pairs the raw metadata is missing, and dropping them gives $-0.048^*$. Bold: largest value per column.}}
\label{tab:homes}
\begin{tabular}{@{}lcccc@{}}
\toprule
Subset (camera) & homes / pairs & IC $-$ \mbox{DINOv3} $\uparrow$ & IC wins $\uparrow$ & leave-one-out $\uparrow$ \\
\midrule
SceneDiff kitchens (egocentric) & 3 / 100 & \textbf{+0.174} [0.134, 0.196]$^*$ & \textbf{3 / 3} & \textbf{+0.161 to +0.187} \\
SceneDiff varied, by pair & 6 / 150 & $-0.040$ [$-0.082$, 0.005] & 69 / 140 & $-0.043$ to $-0.030$ \\
SceneDiff varied, by participant & 6 / 150 & $-0.040$ [$-0.082$, $-0.011$]$^*$ & 1 / 6 & $-0.054$ to $-0.027$ \\
\quad iPhone 15 & 1 / 42 & $-0.050$ [$-0.133$, 0.045] & 27 / 42 & $-0.070$ to $-0.032$ \\
\quad iPhone 14 Pro & 1 / 28 & $-0.001$ [$-0.073$, 0.066] & 11 / 27 & $-0.019$ to $+0.010$ \\
\quad iPad & 1 / 24 & $+0.040$ [$-0.046$, 0.133] & 13 / 23 & $+0.020$ to $+0.064$ \\
\quad iPhone 15 Pro & 1 / 17 & $+0.027$ [$-0.076$, 0.164] & 6 / 12 & $-0.007$ to $+0.089$ \\
\quad iPhone 12 & 1 / 14 & $+0.010$ [$-0.084$, 0.118] & 5 / 14 & $-0.024$ to $+0.042$ \\
\quad five other devices & 4 / 25 & $-0.150$ [$-0.229$, $-0.059$]$^*$ & 7 / 22 & $-0.161$ to $-0.118$ \\
3RScan rescans (RGB-D) & 46 / 1,384 & $+0.009$ [$-0.005$, 0.022] & 12 / 29 & $+0.004$ to $+0.012$ \\
\bottomrule
\end{tabular}
\end{table*}

\begin{table*}[h]
\centering\footnotesize\setlength{\tabcolsep}{4pt}
\caption{\amn{\textbf{Encoder size}: AUC by \mbox{DINOv3} size, same recipe (last two blocks trainable, 12k steps, three seeds). THOR: THOR revisit; CS dark: ChangeSim darkness; SD: SceneDiff kitchens / varied. 3RScan is omitted because its row uses a separate recipe that we did not repeat at larger sizes. Bold: best per column within each encoder block.}}
\label{tab:size}
\begin{tabular}{@{}llcccc@{}}
\toprule
Encoder & Model & THOR $\uparrow$ & CS dark $\uparrow$ & SD kit. $\uparrow$ & SD var. $\uparrow$ \\
\midrule
ViT-S/16 (21M) & \mbox{DINOv3} & 0.524 & 0.257 & 0.553 & \textbf{0.701} \\
 & base & 0.537 & 0.237 & 0.537 & 0.632 \\
 & IC & \textbf{0.769} & \textbf{0.539} & \textbf{0.728} & 0.661 \\
\midrule
ViT-B/16 (86M) & \mbox{DINOv3} & 0.542 & 0.394 & 0.578 & \textbf{0.703} \\
 & base & 0.527 & 0.238 & 0.480 & 0.604 \\
 & IC & \textbf{0.823} & \textbf{0.576} & \textbf{0.755} & 0.679 \\
 & IC $-$ \mbox{DINOv3} & +0.281$^*$ & +0.182$^*$ & +0.177$^*$ & $-$0.023 \\
\midrule
ViT-L/16 (300M) & \mbox{DINOv3} & 0.528 & 0.433 & 0.624 & \textbf{0.694} \\
 & base & 0.529 & 0.288 & 0.507 & 0.617 \\
 & IC & \textbf{0.833} & \textbf{0.611} & \textbf{0.731} & 0.646 \\
 & IC $-$ \mbox{DINOv3} & +0.305$^*$ & +0.177$^*$ & +0.106$^*$ & $-$0.048 \\
\bottomrule
\end{tabular}
\end{table*}

\end{document}